\documentclass[conference]{IEEEtran}
\IEEEoverridecommandlockouts 
\usepackage{times}
\usepackage[numbers]{natbib}
\usepackage{multicol}
\usepackage[bookmarks=true]{hyperref}
\usepackage{amsmath,amssymb}
\usepackage{amsthm}
\usepackage{graphicx}
\usepackage{capt-of}
\usepackage{booktabs}
\usepackage{array}
\usepackage{xcolor}
\usepackage{colortbl}

\usepackage{tabularx}
\usepackage{pifont}
\newcommand{\cmark}{\ding{51}}
\newcommand{\xmark}{\ding{55}}
\usepackage{tikz}
\usetikzlibrary{arrows.meta,calc}

\newcommand{\Iw}{I_{\mathrm{world}}}

\newcommand{\Mm}{M_{\mathrm{o}}}
\newcommand{\Wm}{W_{\mathrm{c}}}
\newcommand{\Lrun}{L_{\mathrm{run}}}
\newcommand{\lev}{\lambda}
\newcommand{\SPL}{\mathrm{SPL}}
\newcommand{\MV}{\mathrm{MV}}
\newcommand{\posv}[2]{+#2}
\newcommand{\srp}[2]{\cellcolor{steel!#1}#2}

\makeatletter\@addtoreset{subsubsection}{section}\makeatother
\newcounter{assump}\renewcommand{\theassump}{A\arabic{assump}}
\newcommand{\assume}{\refstepcounter{assump}(\theassump)}
\newcounter{hyp}

\theoremstyle{definition}
\newtheorem{definition}{Definition}
\newtheorem{theorem}{Theorem}
\newtheorem{lemma}{Lemma}
\newtheorem{proposition}{Proposition}

\newtheorem{problem}{Problem}

\definecolor{steel}{HTML}{1B6FD8}\definecolor{steeltint}{HTML}{EAF3FF}
\definecolor{amber}{HTML}{DF5236}\definecolor{ambertint}{HTML}{FFF0EB}
\definecolor{sage}{HTML}{0E9F6E}\definecolor{sagetint}{HTML}{E7F8F1}
\definecolor{slate}{HTML}{334155}\definecolor{slatefill}{HTML}{FAFBFD}\definecolor{slatedot}{HTML}{64748B}
\definecolor{linkblue}{HTML}{124FA3}
\definecolor{takeawaybg}{HTML}{EAF3FF}
\definecolor{takeawaybar}{HTML}{1B6FD8}
\definecolor{takeawayhead}{HTML}{124FA3}
\newcommand{\takeaway}[2]{%
  \par\vspace{1.5pt}\noindent
  \begingroup\setlength{\fboxsep}{0pt}%
  \colorbox{takeawaybg}{%
    \begin{tabular}{@{}!{\color{takeawaybar}\vrule width 2.2pt}@{\hspace{5pt}}>{\footnotesize\raggedright\arraybackslash}p{\dimexpr\columnwidth-12.2pt\relax}@{\hspace{5pt}}@{}}
      \rule{0pt}{7.2pt}\textbf{\textcolor{takeawayhead}{#1}}\\[0.8pt]
      #2\rule[-2pt]{0pt}{2pt}%
    \end{tabular}%
  }%
  \endgroup\par\vspace{1.5pt}
}
\hypersetup{
    colorlinks=true,
    linkcolor=linkblue,
    filecolor=linkblue,
    urlcolor=black,
    pdfstartview={FitH},
    citecolor=linkblue
}

\newif\ifcameraready
\camerareadytrue

\pdftrailerid{}

\begin{document}
\title{MapNavBench: Diagnosing Navigation with Vision-Language Models under Map-to-World Gaps}

\ifcameraready
\author{\IEEEauthorblockN{Muxin Zhou\IEEEauthorrefmark{1}, Lechen Zhang\IEEEauthorrefmark{1} and Dezhen Song}
\IEEEauthorblockA{Division of Computing and Mathematical Sciences,\\
Mohamed bin Zayed University of Artificial Intelligence (MBZUAI), Abu Dhabi, UAE\\
Email: \{muxin.zhou, lechen.zhang, dezhen.song\}@mbzuai.ac.ae}
\IEEEauthorblockA{\IEEEauthorrefmark{1}Equal contribution.}}
\else
\author{Author Names Omitted for Anonymous Review. Paper-ID 3934}
\fi

\IEEEaftertitletext{\noindent\begin{minipage}{\textwidth}
\centering
\includegraphics[width=\textwidth]{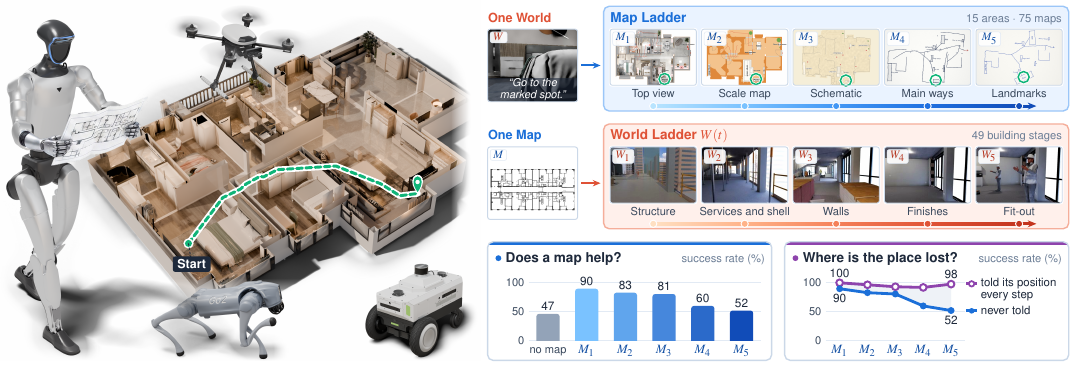}
\captionof{figure}{Left: from the start, the robot must reach the marked spot with only its camera view and a map. Top right: the map ladder, one world $W$ drawn as five levels of human-readable abstract maps, from $M_1$ (a to-scale top view) to $M_5$ (a sketch of landmarks). Middle right: the world ladder, one map $M$ and one building floor at five construction phases, from $W_1$ (structure) to $W_5$ (fit-out). Bottom right: the success rate drops from $M_1$ to $M_5$ when the agent is never told its position; told its position, it stays far above no map at every level. Maps help, and grounding ability, i.e., matching the camera view with the map, is the main limit of frontier models' navigation.}
\label{fig:overview}
\end{minipage}}

\maketitle

\begin{abstract}
Can a robot navigate Disneyland with only a visitor map, or locate victims after an earthquake using a map from before? Maps made for people, such as visitor maps, floor plans and hand-drawn sketches, could let a robot reach a named
  destination without first scanning the place. A vision-language model (VLM) that calls tools can steer such a robot,
  but the map is never the world: it is simplified, out of scale, or out of date. We present MapNavBench, a benchmark
  that makes this map-to-world gap measurable. We formalize the gap as two ladders: a Map Ladder $M_1$--$M_5$, from a
  to-scale top view down to a sketch of landmarks and their links, and a World Ladder $W_1$--$W_5$, in which one fixed
  map meets the same building at successive stages of its construction. We construct 75 ladder maps, 68 worlds and
  {nine} robot embodiments to cover diverse terrain and application tasks. We propose an agentic harness using the Model Context
  Protocol (MCP) {to give every model the same atomic tools for looking and moving. Across 1,120 episodes, the} success rate (SR) falls from 90\% on $M_1$ to 52\% on $M_5$; once told its position on the map, SR on $M_5$ returns to 98\%, indicating that frontier models lack grounding rather than navigation itself, and stale maps cause backtracking detours even when localized. Code, data and run records: \url{https://muxin-zhou.github.io/MapNavBench}.
\end{abstract}

\IEEEpeerreviewmaketitle

\section{Introduction}
\label{sec:intro}
With only the floor plan on the wall, can a robot find a colleague's office? Can it cross a city using a map drawn ten years ago, or carry materials to workers in a building still under construction? Robots steered by tool-calling vision-language models could use human-made maps the same way. But the map is never the world: it leaves things out, it may be out of scale, and the place may have changed since it was drawn. A missed turn can thus mean that the map omitted a passage, that the robot did not recognize the passage in its view, or that the passage no longer exists. Arrival rates alone cannot tell these apart, although each calls for a different fix.

We ask: \emph{when do human-readable maps help embodied agents navigate unfamiliar spaces, and what governs their utility under abstraction and world change?} Studying \emph{end-to-end agentic navigation} with frontier vision-language models (VLMs), we hypothesize that, without a known pose, matching the map to camera views (not map content or reading) limits navigation and that supplying pose recovers most lost arrivals~\cite{dudek1991,levine1982,weisman1981}. By contrast, vision-and-language navigation (VLN) follows verbal routes~\cite{r2r2018,uninavid2024,mapgpt2024}. Such agents are often described as mapless, navigating ``without any maps''~\cite{navid2024}; yet whoever gives the directions, a person or a language model, has already planned the route from a map of the place, drawn or remembered. The map is used all the same, only not by the agent that walks. Map-guided methods, in turn, use sketches or learned routes~\cite{hamnav2025,navirrator2026}, marked goals~\cite{cmn2024}, or one map type without graded omission~\cite{flona2025,floverse2026,pmnav2026,skena2025}, leaving each method tied to one map type or environment, or requiring extra priors such as the true pose or an initial pose on the map~\cite{flona2025,floorplanvln2026,skena2025}.

We make the gap measurable with two ladders (Fig.~\ref{fig:overview}). The \emph{map ladder} keeps the world fixed and changes the map: five maps $M_1$--$M_5$ of one place, from a to-scale top view down to a sketch of landmarks and their links. Each leaves out one more kind of content than the level before. The \emph{world ladder} keeps the map fixed and lets time pass: one floor plan meets the same building floor at five phases of its construction, $W_1$--$W_5$, from bare structure to furnished rooms. MapNavBench contains both outdoor and indoor scenes, holding 75 ladder maps of 15 street scenes and homes, and four building floors spanning {68 worlds} across the world ladder. Every world comes with ground truth of where nine robot embodiments can navigate; different bodies handle different terrain and scenes, which widens the range of applications. The benchmark thus spans visitor guidance (the map ladder), construction-site inspection (the construction stages), and search and rescue (the earthquake-damaged worlds).

Agents act through one server of the Model Context Protocol (MCP), the open standard for agent tool use. Building on prior tools~\cite{mip2026}, it gives every model the same two atomic tools: \texttt{observe} returns the camera view or the map, and \texttt{step} moves the robot. We evaluate two frontier VLMs, Claude Opus~5.5~\cite{anthropic2026opus55} and GPT-6 Astra~\cite{openai2026gpt6astra}, in 1,120 runs. The success rate (SR) drops from 90\% on $M_1$ to 52\% on $M_5$---no longer clearly above the 47\% no-map baseline. Yet once told its pose at every step, SR on $M_5$ reaches 98\%, and a control map marking only the goal achieves the same 98\%: the ability that frontier models lack to bridge the map-to-world gap is \emph{grounding}, matching the camera view to the map; choosing actions once localized is largely in place.

Our contributions are:
\textbf{(1)~Two ladders of the map-to-world gap:} a formal definition that separates what a valid map leaves out (map ladder $M_1$--$M_5$) from how the world moves away from a fixed map over time (world ladder $W_1$--$W_5$). 
\textbf{(2)~MapNavBench:} 75 ladder maps of outdoor and indoor scenes, 68 worlds, and {nine} robot embodiments, with ground truth of where each can walk in simulation.
\textbf{(3)~An MCP harness and an evaluation of two frontier VLMs:} one server and two atomic tools shared by all models, and 1,120 runs that place the bottleneck of map-guided navigation in grounding rather than in navigation itself.

\section{Related Work}
\label{sec:related}
{Our task, agentic navigation under a map-to-world gap, relates to two lines of work} (Table~\ref{tab:related_cmp}).

\textit{{Vision-and-language navigation.}}
{Recent VLN approaches~\cite{r2r2018,sun2026isolationunifiedbenchmarkgeneralpurpose,vlnpe2025,navverse2026}, NavGPT~\cite{navgpt2024}, MapGPT~\cite{mapgpt2024}, and Uni-NaVid~\cite{uninavid2024} follow verbal routes rather than grounding maps---offloading map reading and localization onto the instruction writer---while VSI-Bench~\cite{vsibench2025} exposes VLM spatial limits offline. More broadly, Embodied Agent Interface~\cite{eai2024} and EmbodiedBench~\cite{embodiedbench2025} standardize LLM/VLM evaluation across embodied tasks, and MIP~\cite{mip2026} provides atomic tool interfaces; MapNavBench pairs one shared MCP interface with controlled pose interventions to separate grounding from map reading and planning.}

\textit{{Map-to-world gap navigation.}}
{Classical robotics localizes cameras in 2D maps~\cite{orienternet2023} and architectural plans~\cite{f3loc2024,blum2021}, or navigates sparse and sketch priors~\cite{maplite2018,boniardi2016}. Cognitive cartography studies you-are-here alignment~\cite{levine1982}, legibility~\cite{weisman1981}, and route-sketch distortions~\cite{tversky1999}. By contrast, map-guided methods use sketches or map-to-route translation~\cite{hamnav2025,navirrator2026}, marked goals~\cite{cmn2024}, offline QA~\cite{mapbench2025}, or one map type without a graded omission ladder~\cite{flona2025,floverse2026,pmnav2026,sam2024,skena2025}, and outdoor VLMs struggle without pose~\cite{lostoncampus2026}. On the world-change side, long-term localization~\cite{churchill2013}, {high-definition}-map change detection~\cite{tbv2021}, construction-plan alignment~\cite{blum2021}, and earthquake-rescue field reports~\cite{kruijff2012} document how real sites diverge from static priors. Prior work studies layout/object changes~\cite{spotdiff2022,evonav2026}, satellite priors~\cite{viking2022}, closures~\cite{urbanground2026}, rough sketches~\cite{hamnav2025}, or noisy floor plans~\cite{floorplanvln2026}; critically, none quantitatively defines the map-to-world gap or formalizes it along two orthogonal axes: map abstraction (a map ladder) and physical world change (a world ladder).}

\begin{table}[t]
\caption{Comparison with VLN, map-guided and changing-world benchmarks (\emph{No pose}: no start pose/route; \emph{Diag.}: separates guidance from grounding).}
\label{tab:related_cmp}
\centering\scriptsize
\setlength{\tabcolsep}{2.3pt}
\begin{tabular}{@{}lcccccc@{}}
\toprule
Work & In/Out & No pose & Omit & World & Diag. & Tasks \\
\midrule
R2R / Uni-NaVid~\cite{r2r2018,uninavid2024} & \textcolor{amber}{\xmark} & \textcolor{amber}{\xmark} & \textcolor{amber}{\xmark} & \textcolor{amber}{\xmark} & \textcolor{amber}{\xmark} & \textcolor{steel}{$\circ$} \\
OmniNavBench~\cite{sun2026isolationunifiedbenchmarkgeneralpurpose} & \textcolor{amber}{\xmark} & \textcolor{amber}{\xmark} & \textcolor{amber}{\xmark} & \textcolor{amber}{\xmark} & \textcolor{amber}{\xmark} & \textcolor{sage}{\cmark} \\
FloNa~\cite{flona2025} & \textcolor{amber}{\xmark} & \textcolor{steel}{$\circ$} & \textcolor{amber}{\xmark} & \textcolor{amber}{\xmark} & \textcolor{steel}{$\circ$} & \textcolor{amber}{\xmark} \\
FloVerse~\cite{floverse2026} & \textcolor{amber}{\xmark} & \textcolor{amber}{\xmark} & \textcolor{amber}{\xmark} & \textcolor{amber}{\xmark} & \textcolor{amber}{\xmark} & \textcolor{sage}{\cmark} \\
PM-Nav~\cite{pmnav2026} & \textcolor{amber}{\xmark} & \textcolor{sage}{\cmark} & \textcolor{amber}{\xmark} & \textcolor{amber}{\xmark} & \textcolor{steel}{$\circ$} & \textcolor{amber}{\xmark} \\
SkeNa / HAM-Nav~\cite{skena2025,hamnav2025} & \textcolor{steel}{$\circ$} & \textcolor{amber}{\xmark} & \textcolor{steel}{$\circ$} & \textcolor{amber}{\xmark} & \textcolor{amber}{\xmark} & \textcolor{amber}{\xmark} \\
FloorPlan-VLN~\cite{floorplanvln2026} & \textcolor{amber}{\xmark} & \textcolor{amber}{\xmark} & \textcolor{steel}{$\circ$} & \textcolor{steel}{$\circ$} & \textcolor{amber}{\xmark} & \textcolor{amber}{\xmark} \\
EvoNav-Bench~\cite{evonav2026} & \textcolor{amber}{\xmark} & \textcolor{amber}{\xmark} & \textcolor{amber}{\xmark} & \textcolor{sage}{\cmark} & \textcolor{amber}{\xmark} & \textcolor{amber}{\xmark} \\
\textbf{Ours} & \textcolor{sage}{\cmark} & \textcolor{sage}{\cmark} & \textcolor{sage}{\cmark} & \textcolor{steel}{$\circ$}$^\dagger$ & \textcolor{sage}{\cmark} & \textcolor{steel}{$\circ$}$^\dagger$ \\
\bottomrule
\end{tabular}
\smallskip
\parbox{\columnwidth}{\scriptsize \textcolor{sage}{\cmark}: full; \textcolor{steel}{$\circ$}: partial; \textcolor{amber}{\xmark}: absent. $^\dagger$Ground truth (9 bodies); models on map ladder (Sec.~\ref{sec:results}).}
\end{table}

\section{Diagnosing the Map-to-World Gap}
\label{sec:benchmark}
We study goal-directed navigation under map-to-world gaps assuming \assume\label{assump:static}~a static environment during each trip, \assume\label{assump:goal}~a uniquely marked goal on every map, and \assume\label{assump:reach}~a reachable goal in the reference world. Below we define the gap (Sec.~\ref{sec:task}), the task (Sec.~\ref{sec:prob}), hypotheses and metrics (Sec.~\ref{sec:evaluation}), and the MCP harness (Sec.~\ref{sec:harness}).

\subsubsection{Map-to-World Gap Formulation}\label{sec:task}
A \emph{world} $W$ is one physical state of a place, pairing an overhead view with its true metric way graph of places (junctions, named landmarks, exits) and navigable corridors measured in NVIDIA Isaac Sim~5.1. A \emph{map} $M$ gives an agent a rendered map image and its matching text graph. We call $M$ \emph{valid} in $W$ if every drawn place and corridor actually exists in $W$ with the same connectivity and turn order: a valid map may \emph{omit} details, whereas invented, altered, or blocked elements \emph{contradict} $W$. \emph{Guidance} is the route information in the map; \emph{grounding} indicates matching the map to camera views.

\noindent\textbf{Gap level.}
Maps differ from worlds along four ordered dimensions: (1)~appearance (overhead imagery), (2)~metric scale (distances and angles), (3)~ways (corridors and connections), and (4)~places (junctions). Let $\Omega \subseteq \{1,2,3,4\}$ collect the dimensions where $M$ and $W$ disagree: appearance missing or mismatched~(1); distances off from a single uniform scale~(2); a way omitted or contradicted, including a blocked corridor~(3); or a non-landmark place omitted, added, split, or merged~(4). The gap level is
\begin{equation}
  \lev(M,W) = 1 + \max(\Omega \cup \{0\}) \in \{1,\ldots,5\},
  \label{eq:gap-level}
\end{equation}
with $\lev{=}1$ for exact agreement and $\lev{=}5$ for place-level abstraction or change. Validity is tracked separately so omission and contradiction remain distinct.

\begin{figure}[t]
\centering
\makebox[\columnwidth][l]{\scriptsize\textbf{Map ladder} (fixed $W$): abstraction $M_1 \rightarrow M_5$}\par\vspace{0.5pt}
\noindent
{\setlength{\fboxsep}{0pt}\setlength{\fboxrule}{0.25pt}\color{slatedot}%
\begin{minipage}[t]{0.19\columnwidth}\centering
\fbox{\includegraphics[width=\linewidth]{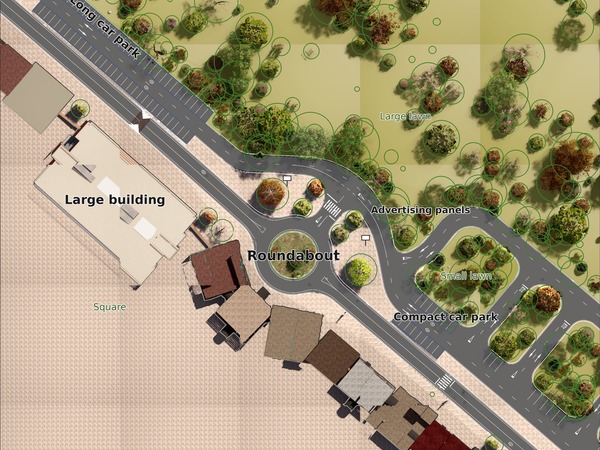}}\par\vspace{0.5pt}
{\fontsize{6}{7}\selectfont\color{black}M\textsubscript{1}: top view\par}
\end{minipage}\hfill
\begin{minipage}[t]{0.19\columnwidth}\centering
\fbox{\includegraphics[width=\linewidth]{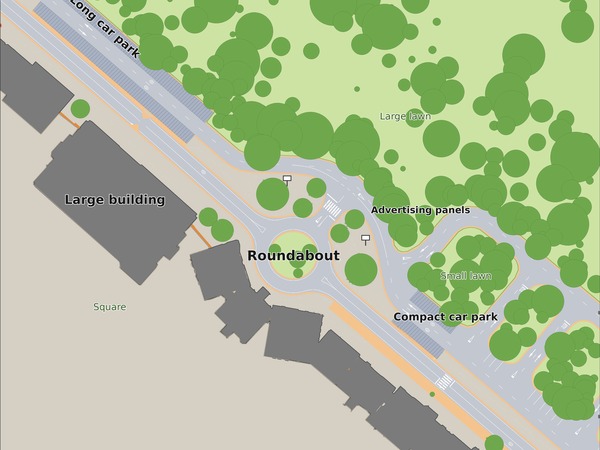}}\par\vspace{0.5pt}
{\fontsize{6}{7}\selectfont\color{black}M\textsubscript{2}: --image\par}
\end{minipage}\hfill
\begin{minipage}[t]{0.19\columnwidth}\centering
\fbox{\includegraphics[width=\linewidth]{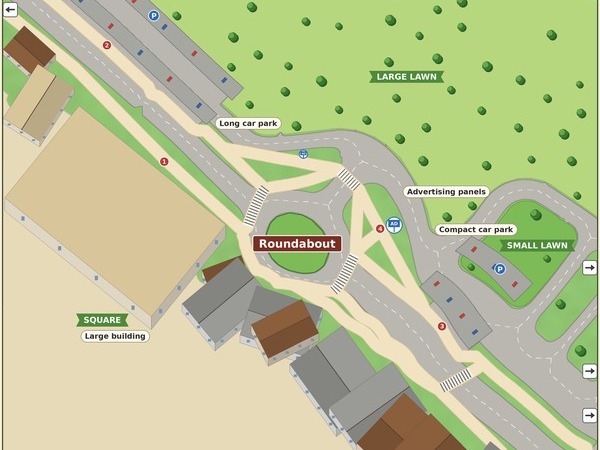}}\par\vspace{0.5pt}
{\fontsize{6}{7}\selectfont\color{black}M\textsubscript{3}: --scale\par}
\end{minipage}\hfill
\begin{minipage}[t]{0.19\columnwidth}\centering
\fbox{\includegraphics[width=\linewidth]{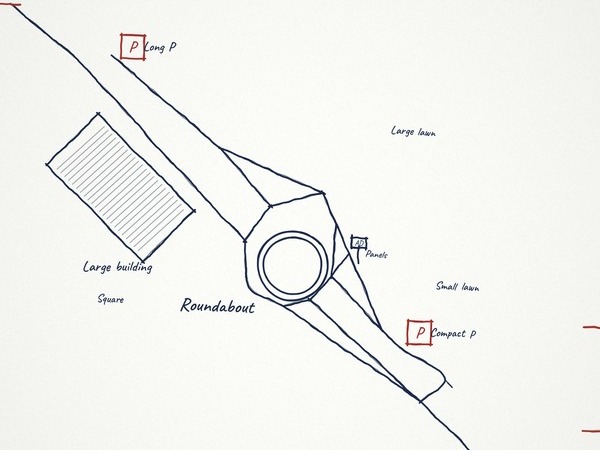}}\par\vspace{0.5pt}
{\fontsize{6}{7}\selectfont\color{black}M\textsubscript{4}: --ways\par}
\end{minipage}\hfill
\begin{minipage}[t]{0.19\columnwidth}\centering
\fbox{\includegraphics[width=\linewidth]{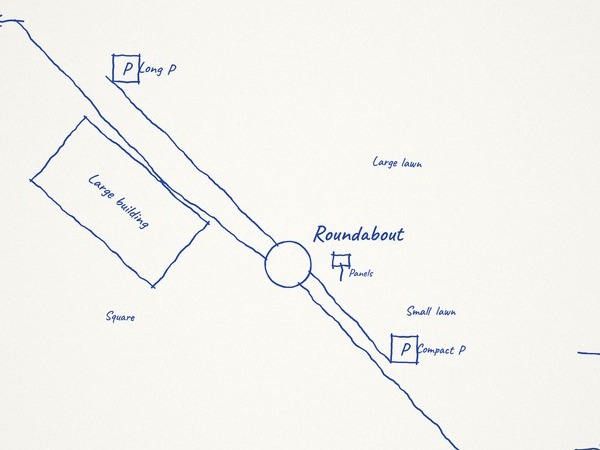}}\par\vspace{0.5pt}
{\fontsize{6}{7}\selectfont\color{black}M\textsubscript{5}: --junctions\par}
\end{minipage}}\par
\vspace{1pt}
\makebox[\columnwidth][l]{\scriptsize\textbf{World ladder} (fixed $M$): construction phase $W_1 \rightarrow W_5$}\par\vspace{0.5pt}
\noindent
{\setlength{\fboxsep}{0pt}\setlength{\fboxrule}{0.25pt}\color{slatedot}%
\begin{minipage}[t]{0.19\columnwidth}\centering
\fbox{\includegraphics[width=\linewidth]{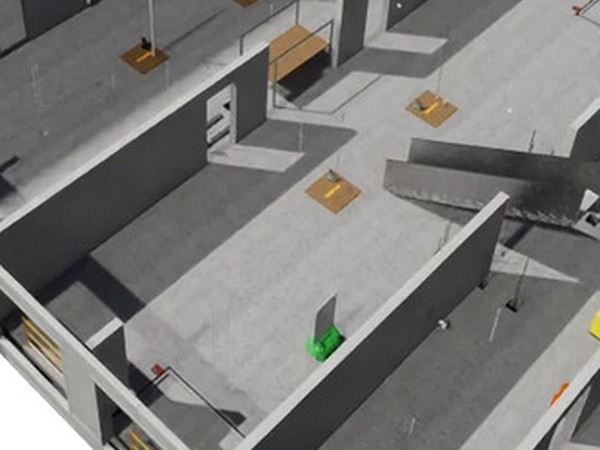}}\par\vspace{0.5pt}
{\fontsize{6}{7}\selectfont\color{black}W\textsubscript{1}: structure\par}
\end{minipage}\hfill
\begin{minipage}[t]{0.19\columnwidth}\centering
\fbox{\includegraphics[width=\linewidth]{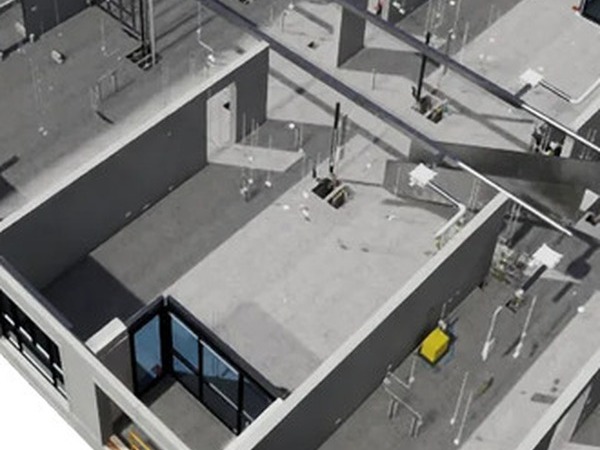}}\par\vspace{0.5pt}
{\fontsize{6}{7}\selectfont\color{black}W\textsubscript{2}: services\par}
\end{minipage}\hfill
\begin{minipage}[t]{0.19\columnwidth}\centering
\fbox{\includegraphics[width=\linewidth]{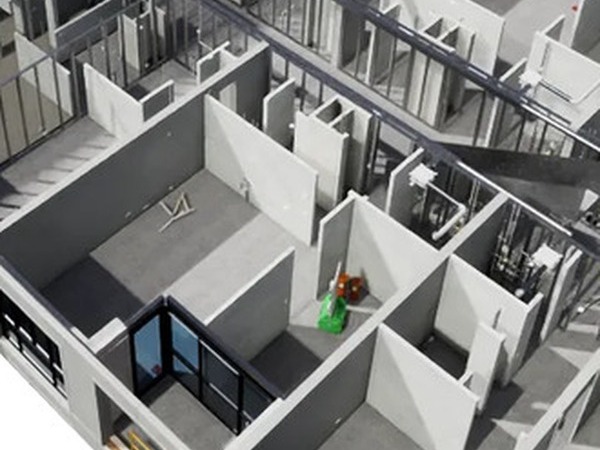}}\par\vspace{0.5pt}
{\fontsize{6}{7}\selectfont\color{black}W\textsubscript{3}: walls\par}
\end{minipage}\hfill
\begin{minipage}[t]{0.19\columnwidth}\centering
\fbox{\includegraphics[width=\linewidth]{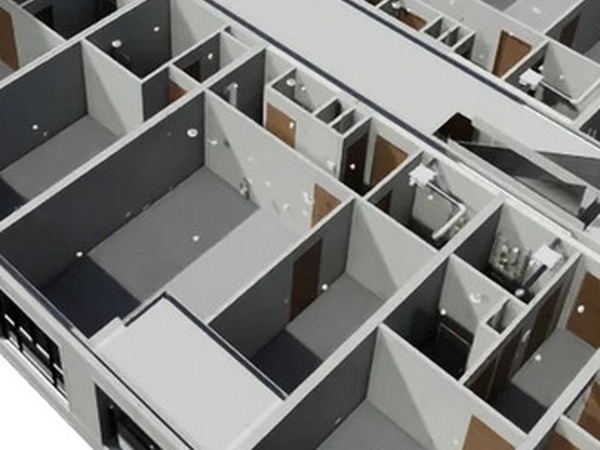}}\par\vspace{0.5pt}
{\fontsize{6}{7}\selectfont\color{black}W\textsubscript{4}: finishes\par}
\end{minipage}\hfill
\begin{minipage}[t]{0.19\columnwidth}\centering
\fbox{\includegraphics[width=\linewidth]{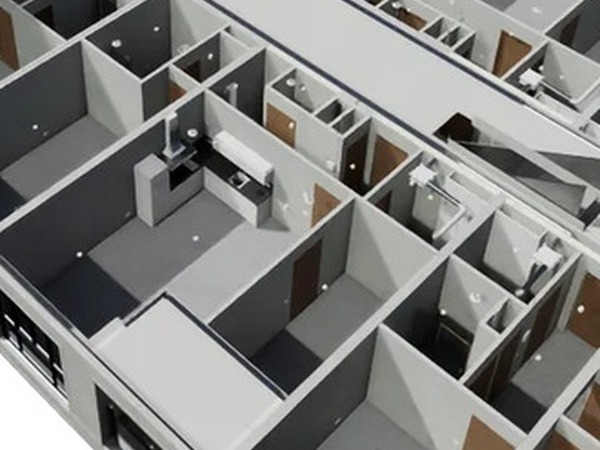}}\par\vspace{0.5pt}
{\fontsize{6}{7}\selectfont\color{black}W\textsubscript{5}: fit-out\par}
\end{minipage}}\par
\caption{\textbf{Two orthogonal ladders.} Top: map ladder on an outdoor street scene, each rung omitting one dimension while staying valid. Bottom: zoomed-in floor on the world ladder, from structure through shell to fit-out.}
\label{fig:ladders}
\end{figure}

\noindent\textbf{Two orthogonal ladders.}
To separate abstraction from physical change (Figs.~\ref{fig:overview}, {\ref{fig:ladders}}; Table~\ref{tab:ladders}), we vary one axis at a time while holding the other fixed:
\begin{itemize}\setlength{\itemsep}{1pt}\setlength{\parskip}{0pt}\setlength{\topsep}{2pt}
  \item \emph{Map ladder ($M_1$--$M_5$, fixed world $W$).} Each rung drops one more dimension while keeping the map valid, connected, and landmark-preserving ($\lev(M_i,W){=}i$, Eq.~\eqref{eq:gap-level}, $i\in\{1,\ldots,5\}$), progressing from a to-scale top view down to a hand-drawn-style landmark sketch.
  \item \emph{World ladder ($W_1$--$W_5$, fixed map $M$).} Holding a floor plan drawn at build time $\tau_0$ ($W_0{=}W(\tau_0)$), the building evolves across construction stages $\tau$ with map age $a = \tau - \tau_0$ ($a{<}0$: not yet built; $a{>}0$: changed after mapping). Stages group monotonically into five building-schedule phases (thresholds in the dataset). For each stage, trip, and robot embodiment, we record reachability, shortest path length, and the detour factor, the path length relative to its build-time value. 
\end{itemize}

\begin{table}[t]
\caption{Map ladder and world ladder definitions.}
\label{tab:ladders}
\centering\scriptsize
\setlength{\tabcolsep}{3.0pt}
\renewcommand{\arraystretch}{1.0}
\begin{tabular*}{\columnwidth}{@{}l@{\hspace{4pt}}l@{\extracolsep{\fill}}l@{\extracolsep{0pt}\hspace{4pt}}l@{}}
\toprule
\multicolumn{2}{@{}l}{\textbf{Map ladder (fixed $W$)}} & \multicolumn{2}{l@{}}{\textbf{World ladder (fixed $M$)}} \\
\midrule
$M_1$ & To-scale top view + graph & $W_1$ & Structure, $a<0$ \\
$M_2$ & Drop image (scale kept) & $W_2$ & Services and shell, $a<0$ \\
$M_3$ & Warp layout (drop scale) & $W_3$ & Walls, $a<0$ \\
$M_4$ & Drop side ways & $W_4$ & Finishes, $a=0$ \\
$M_5$ & Merge non-landmark junctions & $W_5$ & Fit-out, $a>0$ \\
\bottomrule
\end{tabular*}
\end{table}
The two ladders are numbered independently. For $M_1$ and $M_2$, shortest routes are unchanged; map guidance drops only when warping, dropping ways, or merging junctions alters the shortest route.

\subsubsection{Problem Formulation}\label{sec:prob} Given the goal request $g$, the map $M$, and four egocentric RGB camera views $o_t$ at each step $t$, the agent outputs an action $u_t$: walk, turn, or declare arrival, which ends the trip. By default it is told neither its pose nor a route.

\subsubsection{Diagnostic Hypotheses and Metrics}\label{sec:evaluation}
\begin{figure}[t]
\centering
\includegraphics[width=\columnwidth]{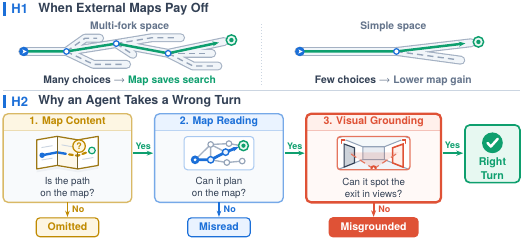}
\caption{Evaluation framework for \textbf{H1--H2} (Eq.~\eqref{eq:route-bits}): {decision load $\Iw$ sets the $\MV$ ceiling; gates ($\kappa_j,\rho_j,\gamma_j$) charge each missed bit to its first failure.}}
\label{fig:framework}
\end{figure}

{To answer our question (Sec.~\ref{sec:intro}), we test three hypotheses (\textbf{H1--H3}; Fig.~\ref{fig:framework}) as research questions (RQ1--RQ3) in Sec.~\ref{sec:results}.}

\textbf{H1 (Map Utility).} Maps help most on branching layouts where blind search wanders, and can hurt in compact spaces when abstract forks mislead. Each junction $j$ along the shortest route with $k_j{>}1$ onward exits carries $b_j=\log_2 k_j$ \emph{route bits}~\cite{rosvall2005}, summing to \emph{decision load} $\Iw=\sum_j b_j$. We expect a higher SR on the detailed maps ($M_1$, $M_2$) than on the sketches ($M_4$, $M_5$) and utility scaling with $\Iw$. We report success rate (SR), {Success weighted by Path Length (SPL)} ($\mathrm{succ}\cdot L/\max(L,\Lrun)$, {arrival $\mathrm{succ}\in\{0,1\}$}, shortest $L$, walked $\Lrun$~\cite{anderson2018evaluation}), and map value $\MV(M)=100\times(\SPL(M)-\SPL(\emptyset))$, where $\emptyset$ indicates no map.

\textbf{H2 (Grounding vs.\ Guidance).} Along $M_1$--$M_5$, arrival rates conflate missing content, misreading, and failed visual grounding. As Fig.~\ref{fig:framework} shows, at each junction $j$ of weight $b_j$, three sequential indicators $\kappa_j,\rho_j,\gamma_j\in\{0,1\}$ test whether the map retains a shortest-route exit ($\kappa_j$), the agent plans it from the map ($\rho_j$), and picks a valid exit from camera views ($\gamma_j$). Missed bits split into content ($R_{\mathrm c}$), reading ($R_{\mathrm r}$), and grounding/execution ($R_{\mathrm g}$):
\begin{equation}
  R=\sum_j b_j(1-\kappa_j\rho_j\gamma_j)
   =R_{\mathrm c}+R_{\mathrm r}+R_{\mathrm g},
  \label{eq:route-bits}
\end{equation}
with $R_{\mathrm c}=\sum_j b_j(1-\kappa_j)$, $R_{\mathrm r}=\sum_j b_j\kappa_j(1-\rho_j)$, and $R_{\mathrm g}=\sum_j b_j\kappa_j\rho_j(1-\gamma_j)$. We expect the true pose to recover most lost arrivals and $R_{\mathrm g}$ to dominate missed bits.

\textbf{H3 (Contradiction vs.\ Omission).} When a mapped corridor closes in $\Wm$ ($W_0$ with that way closed; shortest path $L_{\mathrm{c}}$), a stale map $M_1$ steers even a localized agent down the blocked branch. If the agent walks depth $d_{\mathrm c}{>}0$ from a junction into that dead end and must backtrack, any successful walk satisfies
\begin{equation}
  \Lrun\ge L_{\mathrm{c}}+2d_{\mathrm c}.
  \label{eq:backtrack}
\end{equation}
An ideal navigator~\cite{stankiewicz2006lost} given $\Mm$ ($M_1$ with that way omitted) avoids the excursion and gains SPL $\ge 2d_{\mathrm c}/(L_{\mathrm{c}}+2d_{\mathrm c})$ over a backtracking agent. We expect $\Mm$ to beat $M_1$ on SPL in $\Wm$, reversing their $W_0$ ranking.

\subsubsection{Shared MCP Harness}\label{sec:harness}
\begin{figure}[t]
\centering
\includegraphics[width=\columnwidth]{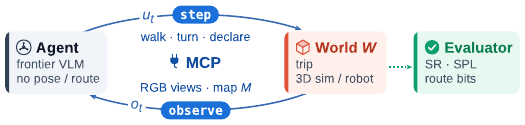}
\caption{One MCP server gives every model the same two tools, \texttt{observe} and \texttt{step}; only the ask-once settings add a third tool that returns the pose. The evaluator alone holds the true pose and ways.}
\label{fig:harness}
\end{figure}

Every model runs through one Model Context Protocol (MCP) server~\cite{mip2026} (Fig.~\ref{fig:harness}) exposing two atomic tools: \texttt{observe} (four RGB views, map image, text graph) and \texttt{step} (walk, turn, declare arrival). New methods or localization modules plug in as additional MCP servers on the same trips. 

\begin{table*}[t]
\caption{Map-ladder navigation (SR in \%, $\MV$ = SPL gain over no map).}
\label{tab:frontier_model_ladder_map}
\centering\scriptsize
\setlength{\tabcolsep}{2.9pt}
\begin{tabular}{@{}llcc@{\hspace{10pt}}*{10}{c}@{\hspace{10pt}}cc@{}}
\toprule
 & & \multicolumn{2}{c}{$M_1$, pose told} & \multicolumn{2}{c}{$M_1$} & \multicolumn{2}{c}{$M_2$} & \multicolumn{2}{c}{$M_3$} & \multicolumn{2}{c}{$M_4$} & \multicolumn{2}{c}{$M_5$} & \multicolumn{2}{c}{No map} \\
\cmidrule(r){3-4}\cmidrule(lr){5-6}\cmidrule(lr){7-8}\cmidrule(lr){9-10}\cmidrule(lr){11-12}\cmidrule(lr){13-14}\cmidrule(l){15-16}
Area & Model & SR~($\uparrow$) & $\MV$~($\uparrow$) & SR~($\uparrow$) & $\MV$~($\uparrow$) & SR~($\uparrow$) & $\MV$~($\uparrow$) & SR~($\uparrow$) & $\MV$~($\uparrow$) & SR~($\uparrow$) & $\MV$~($\uparrow$) & SR~($\uparrow$) & $\MV$~($\uparrow$) & SR~($\uparrow$) & SPL~($\uparrow$) \\
\midrule
Outdoor & Claude Opus 5.5 & 100 & \posv{40}{57} & 70 & \posv{29}{26} & 60 & \posv{26}{23} & 50 & \posv{21}{16} & 20 & 0 & 20 & \posv{10}{2} & 20 & 16 \\
        & GPT-6 Astra     & 100 & \posv{40}{50} & 85 & \posv{40}{49} & 80 & \posv{40}{46} & 85 & \posv{40}{50} & 60 & \posv{30}{27} & 45 & \posv{19}{14} & 25 & 21 \\
\midrule
Indoor  & Claude Opus 5.5 & 100 & \posv{39}{39} & 100 & \posv{35}{34} & 92 & \posv{24}{20} & 92 & \posv{17}{11} & 71 & 0 & 71 & \posv{12}{5} & 67 & 22 \\
        & GPT-6 Astra     & 100 & \posv{22}{17} & 100 & \posv{21}{16} & 96 & \posv{22}{18} & 92 & \posv{16}{10} & 83 & \posv{12}{5} & 67 & \posv{9}{1} & 67 & 42 \\
\midrule
\multicolumn{2}{@{}l}{\textbf{Pooled mean}} & \srp{54}{100} & \posv{40}{40} & \srp{45}{90} & \posv{33}{31} & \srp{39}{83} & \posv{29}{26} & \srp{37}{81} & \posv{25}{21} & \srp{18}{60} & \posv{14}{7} & \srp{11}{52} & \posv{12}{5} & \srp{6}{47} & 26 \\
\midrule
\multicolumn{2}{@{}l}{Pooled mean, pose told} & -- & -- & 100 & \posv{40}{40} & 97 & \posv{36}{35} & 93 & \posv{40}{40} & 92 & \posv{35}{34} & 98 & \posv{35}{34} & \multicolumn{2}{c}{--} \\
\bottomrule
\end{tabular}
\end{table*}

\section{\texorpdfstring{Experiments and Findings}{Experiments and Findings}}
\label{sec:results}
The Map Ladder contains 75 maps across both indoor and outdoor scenes, each scene drawn at $M_1$--$M_5$. The World Ladder contains 68 worlds of four building floors, derived from building information models (BIM). Every world ships traversability, reachability, and shortest-path ground truth for nine robot embodiments: one humanoid, three quadrupeds, three wheeled robots, and two aerial robots (Fig.~\ref{fig:overview}). 

We evaluate two frontier VLMs---Claude Opus~5.5 and GPT-6 Astra---through the same MCP server and tools (Fig.~\ref{fig:harness}). Three controlled interventions isolate each axis against evaluator ground truth: (i)~map detail: no map and each of $M_1$--$M_5$; (ii)~pose feedback: the agent's pose on the map (position and heading) never told, told at every step, told once at the start, or available through one pose query (ask once); and (iii)~the depiction of one corridor: $M_1$ against $\Mm$, before and after the corridor closes. Interventions (i) and (ii) form 16 settings, and each model runs every trip once in each: 31 trips to 22 goals across six held-out areas in $W_0$~\cite{grutopia2024,navverse2026,carla2017}, with Table~\ref{tab:frontier_model_ladder_map} reporting goal-weighted means. Intervention (iii) is a closed-way probe in a separate development building, on eight trip--closure pairs with the pose told at every step and two repeats per model.

A run ends when the agent declares arrival or gives up, leaves the area, or exhausts a budget: time, model calls, cost, context, or a walking distance of at least twice the shortest route. It succeeds only if the agent declares arrival within 3\,m of the goal in outdoor scenes and 1\,m in indoor scenes. Metrics (SR, SPL, $\MV$) follow Sec.~\ref{sec:evaluation}. Comparisons are paired within trips and tested over the 22 goals by a paired $t$ test and an exact sign-flip test, both at 5\%. Four comparisons are primary and tested in a fixed order: \textit{detailed maps} ($M_1,M_2$) against \textit{sketches} ($M_4,M_5$) without the pose; the pose at every step, and then one pose query, against no pose on the sketches; and the change of the first difference once the pose is told. The others use Holm's correction~\cite{holm1979}. Any two settings count as practically equal when their SR difference stays statistically within $\pm$10 points.

\subsubsection{RQ1 (H1): When a Simpler Map Still Helps}\label{sec:rq1}We compare each map level with blind search on identical $W_0$ trips, indoors and outdoors (Table~\ref{tab:frontier_model_ladder_map}).
A to-scale map nearly doubles the arrival rate, lifting success from 47\% without a map to 90\% on $M_1$. Dropping the top view or true scale preserves most of this gain, whereas omitting side ways or merging junctions cuts arrival sharply. Overall, detailed maps outperform sketches by 30 points, and neither sketch is clearly better than blind search.
$M_2$ and $M_3$ drop the top view and the true scale, but they still draw every way and place, so the agent can follow its route from junction to junction. $M_4$ leaves out side ways and $M_5$ also merges places: the camera now shows junctions that the map does not, and the agent loses track of where it is. {In two thirds of the failed sketch runs the agent never declares arrival and mostly reaches its walking limit or leaves the area; in the others it declares arrival at a wrong spot.} The world matters as well: homes are small enough to search, so two thirds of the indoor trips succeed with no map, whereas street scenes are too large to search blindly and gain the most arrivals from a map.

\takeaway{Finding (H1): Maps Help Even in Sketch Form}{%
Without pose, maps keeping every way and junction keep most of the gain over blind search, reaching 81\% to 90\% success against 47\% without a map. Omitting ways or merging junctions drops arrival to 60\% and 52\%, no longer clearly above no map. Maps pay most where the space is too large to search.}

\begin{table}[t]
\caption{Matched pose-switch ablations (SR \%; bottom: goal-only control vs.\ $M_1$). {\scriptsize$^{\ddagger}$}Descriptive.}
\label{tab:ablation_gap}
\centering\scriptsize
\setlength{\tabcolsep}{3.0pt}
\renewcommand{\arraystretch}{1.05}
\begin{tabular*}{\columnwidth}{@{}l@{\extracolsep{\fill}}lrrr@{}}
\toprule
\rowcolor{slatefill}\multicolumn{5}{@{}l}{\textbf{Pose-switch ablation on $M_4,M_5$ (and $M_1$ / goal-only)}} \\
\textbf{Input arm} & \textbf{Prior analogue} & \textbf{Opus} & \textbf{Astra} & \textbf{Pool.} \\
\midrule
No pose & Ours & 48 & 65 & 56 \\
Start pose$^{\ddagger}$ & Start~\cite{floorplanvln2026,skena2025} & 73 & 76 & 74 \\
Ask once & One-shot query & 74 & 81 & 77 \\
Pose every step & GT pose~\cite{flona2025} & 92 & 98 & 95 \\
Goal only + pose$^{\ddagger}$ & Control & 95 & 100 & 98 \\
Start pose ($M_1$)$^{\ddagger}$ & Exploratory & 95 & 84 & 90 \\
\bottomrule
\end{tabular*}
\end{table}

\begin{figure}[t]
\centering
\begin{minipage}[b]{0.485\columnwidth}
\centering
\includegraphics[width=\linewidth]{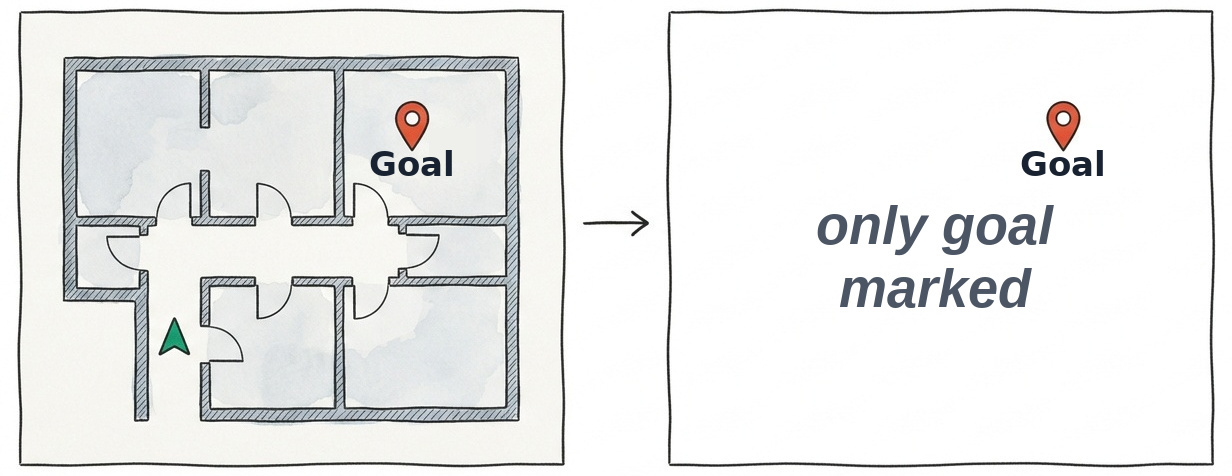}
\caption{Goal-only control vs.\ full map $M_1$ (pose every step).}
\label{fig:goal_only}
\end{minipage}\hfill
\begin{minipage}[b]{0.485\columnwidth}
\centering
\includegraphics[width=\linewidth]{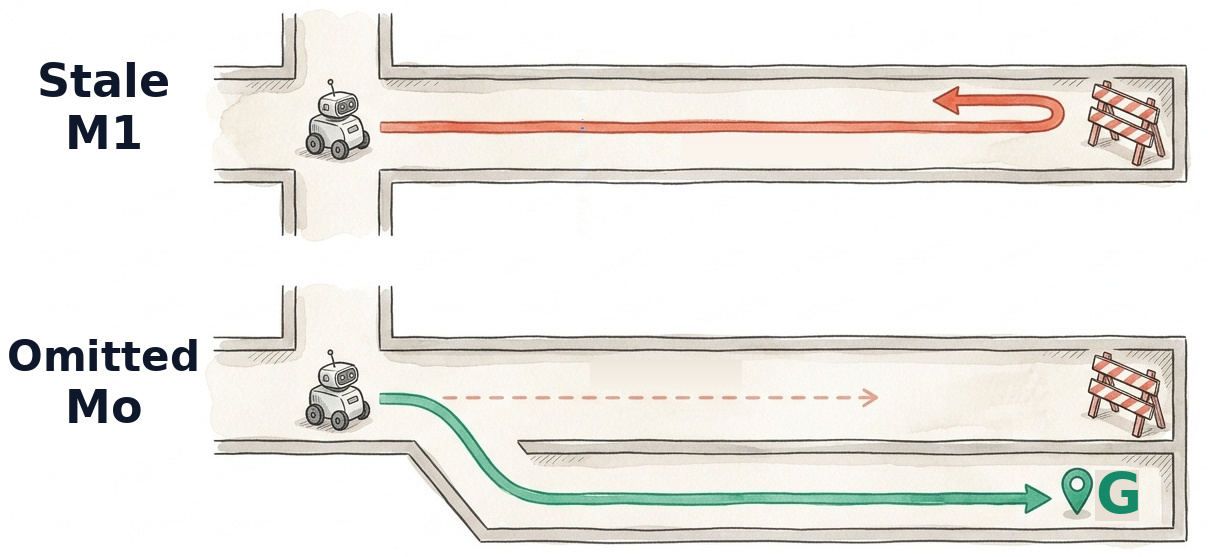}
\caption{Corridor-closure test ($G$: goal; Eq.~\eqref{eq:backtrack}).}
\label{fig:corridor}
\end{minipage}
\end{figure}

\begin{figure}[t]
\centering
\includegraphics[width=0.90\columnwidth]{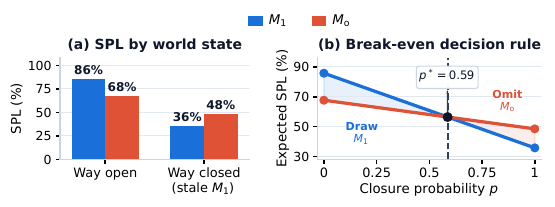}
\caption{When to omit a doubtful shortcut (pose told): drawing it ($M_1$, way drawn) beats omitting it ($\Mm$, way omitted) until closure exceeds 59\% ($p^*{=}0.59$).}
\label{fig:closure_decision}
\end{figure}

\begin{figure}[t]
\centering
\includegraphics[width=0.90\columnwidth]{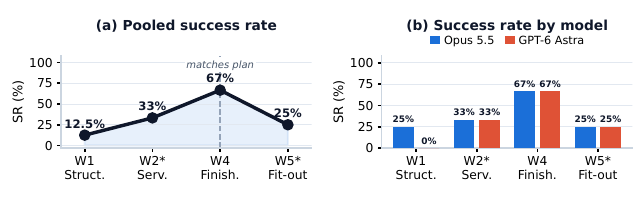}
\caption{World-ladder navigation under no pose setup.}
\label{fig:world_pilot}
\end{figure}

\subsubsection{RQ2 (H2): Why an Agent Can Read a Map and Still Get Lost}\label{sec:rq2}A wrong turn can come from misreading which exit the map prescribes or from failing to recognize that exit in the camera view. We separate the two on identical $M_4,M_5$ trips by switching the pose aid (Table~\ref{tab:ablation_gap}).
Told its pose at every step, the agent reaches an SR of 95\% on the sketches, against 56\% without it and level with the detailed maps under the same aid. A single pose, told at the start or asked for once, recovers about half of this gain.
With the pose told at every step, a control map marking only the goal (Fig.~\ref{fig:goal_only}) matches $M_5$ at 98\% SR, averaging 0.63 SPL versus 0.60 on $M_5$ while reducing API cost by 34\% relative to $M_5$ (Table~\ref{tab:ablation_gap}).
What fails without pose is \emph{grounding}, knowing which point of the map it has reached. With the pose at every step the wandering stops: no run on $M_1$--$M_5$ reaches the walking limit or leaves the area. The start pose alone recovers only half of the gain, so the agent also loses track along the route: each junction that the sketch leaves out can throw it off again. One pose query is worth about the same, because the agents do not save it for that moment; most ask before the first step. On $M_1$ the start pose adds nothing: a detailed map lets the agent find its start by itself, and the runs that still fail are recovered only by the pose at every step, where detailed maps and sketches reach 98\% and 95\%, compared to 86\% and 56\% without pose. 

\takeaway{Finding (H2): Grounding Limits Arrival}{%
With its pose known along the route, an agent arrives as often with a landmark sketch, or with a map marking only its goal, as with a to-scale map: once it knows where it is, the map's detail adds little. A single pose fix is not enough.}

\subsubsection{RQ3 (H3): What Changes When a Mapped Passage Closes}\label{sec:pilot}A corridor on the map can be right or out of date. With the pose told, we compare the map that shows one corridor ($M_1$) with the map that leaves it out ($\Mm$), while the corridor is open and after it has closed (Fig.~\ref{fig:closure_decision}, Fig.~\ref{fig:corridor}).
With its pose told, the agent arrives in every probe run, so an incomplete or stale map costs path length, not arrival. It costs in both directions: omitting a usable shortcut drops SPL from 86\% to 68\%, and a stale map drawing a blocked way drops it from 48\% to 36\%.
The agents follow the map until the way ends. On the stale map they enter the blocked branch in nine runs out of ten and walk it almost to the closure, although the closure is in view after the first third of the way. This is the backtrack of Eq.~\eqref{eq:backtrack}.

\takeaway{Finding (H3): A Stale Map Costs a Localized Agent Detours}{%
An agent that knows its pose still arrives when its map is incomplete or stale, but it walks farther: it pays for a missing shortcut and for a false one. Omitting a doubtful passage pays only when the passage is likely closed (break-even closure probability about 0.6 in this probe); turning back when the closure first comes into view would save most of the backtrack.}

\subsubsection{World-Ladder Pilot: Construction Phases}\label{sec:wl_pilot}In no-pose runs (Fig.~\ref{fig:world_pilot}), success rate rises from $W_1$ (12.5\%) through $W_2$ (33\%) to $W_4$ (67\%) as construction brings the physical world closer to the finished floor plan. After fit-out ($W_5$), added furniture and changes move the world away from the bare plan again, reopening the map-to-world gap and dropping SR back to 25\%, and both models mirror this same pattern.


\section{Implications, Limitations and Future Work}
\label{sec:design}\label{sec:discussion}
We can now answer our opening question: human-readable maps help even under a map-to-world gap, and frontier models' navigation ability aligns with that gap's size. (1)~Without pose, detailed maps beat blind search; more abstract maps need pose. (2)~The main bottleneck of frontier-model navigation under a map-to-world gap is grounding. (3)~Localized agents pay path length for stale maps; omitting a doubtful way pays once likely closed (Fig.~\ref{fig:closure_decision}). (4)~Under a changing world, frontier-model navigation performance aligns with the size of the map-to-world gap (Fig.~\ref{fig:world_pilot}).

\emph{Limitations and future work.} Future work will examine how frontier models perform in additional scenarios such as earthquake rescue. Along the map ladder, we will also vary omission and abstraction continuously---for example, the fraction of landmarks or ways removed and how strongly landmark or road symbols are simplified or transformed---to measure how each factor affects agentic navigation across map-to-world gaps~\cite{levine1982,weisman1981}, informing both agent-oriented map design and stronger harnesses and navigation policies. Finally, we plan outdoor trials on a \emph{Unitree B2} quadruped.

\clearpage
\renewcommand{\bibfont}{\footnotesize}
\bibliographystyle{plainnat}
\bibliography{refs}

\end{document}